\documentclass[conference]{IEEEtran}
\usepackage{times}

\usepackage[numbers]{natbib}
\usepackage{multicol}
\usepackage{graphicx}
\usepackage{amsmath,amssymb}
\usepackage{array,tabularx}
\usepackage{multirow}
\usepackage[table]{xcolor}
\definecolor{oursbg}{RGB}{252,228,207}

\usepackage{capt-of}
\usepackage[bookmarks=true]{hyperref}
\usepackage{booktabs}

\makeatletter
\let\@oldmaketitle\@maketitle
\renewcommand{\@maketitle}{\@oldmaketitle
  \begin{center}
  \vbox{\offinterlineskip
  \hbox to\textwidth{\hfil\includegraphics[width=0.9\textwidth]{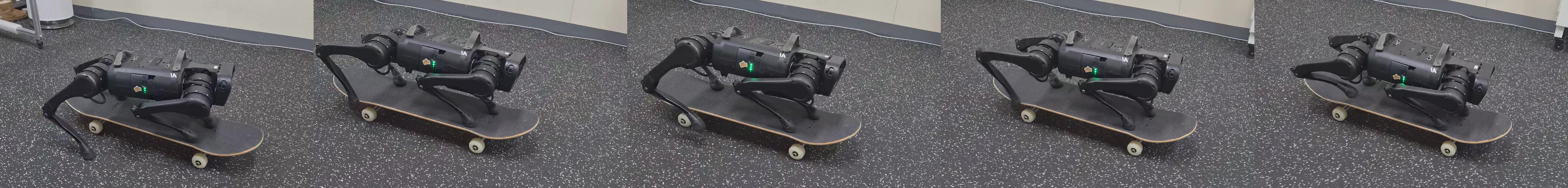}\hfil}
  \hbox to\textwidth{\hfil\includegraphics[width=0.9\textwidth]{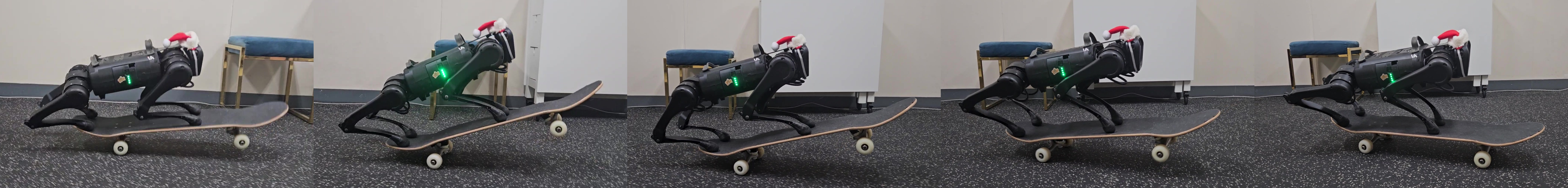}\hfil}
  \hbox to\textwidth{\hfil\includegraphics[width=0.9\textwidth]{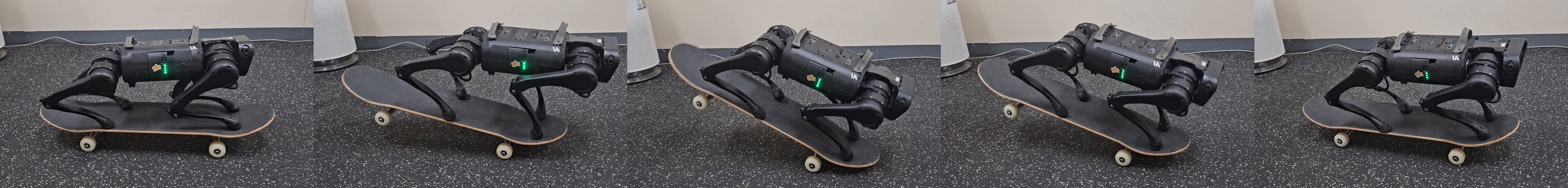}\hfil}}
  \captionof{figure}{
  A Unitree A1 skateboarding with proprioception only. Top: push-to-glide transition. Middle: tail manual. Bottom: nose manual.
  }
  \label{fig:teaser}
  \end{center}\vspace{2mm}}
\makeatother

\IEEEoverridecommandlockouts
\begin{document}

\title{TrickDog: Learning Quadrupedal Skateboarding Tricks via Interaction-Gated Reference Progress}

\author{\IEEEauthorblockN{Kyungeon Byeon, Jinhwan Huhr, Yoonsang Lee}
\IEEEauthorblockA{Department of Computer Science, Hanyang University, Seoul, Republic of Korea}
\thanks{Corresponding author: Yoonsang Lee (yoonsanglee@hanyang.ac.kr). Project page: \url{https://cgrhyu.github.io/publications/2027-trickdog.html}}}

\maketitle
\setcounter{figure}{1}

\begin{abstract}
We aim to enable a quadrupedal robot to perform skateboarding tricks such as manuals, beyond basic maneuvers such as glide and push. Since tricks require poses and contacts in a prescribed order that is hard to specify through rewards alone, we imitate the pose and contact patterns of reference motions. In standard motion imitation, however, brief contact transitions can be diluted in a weighted sum of rewards, and the reference can advance even when contacts are wrong. We hypothesize that using whether each foot's contact target and the board state match the reference as an additional progress condition reproduces the required contact patterns and board states more accurately, and that this condition can be estimated from proprioception alone for real-world deployment. Our framework (1) obtains references from generated videos of skateboarding dogs, (2) gates reference progress with an interaction gate on contact targets and board state, and (3) estimates this gate on the real robot with GateNet as a continuous gate, with two-step training that fine-tunes the policy to the estimate. In simulation, time-based progress reproduced 21.5\% of reference ground contacts, versus 98.7\% for ours. On a real Unitree A1, both the continuous gate and two-step training were needed for stable push, and the robot performed glide, push, tail manual, and nose manual without foot contact sensors or external sensing.
\end{abstract}

\IEEEpeerreviewmaketitle

\section{Introduction}
\label{sec:intro}

Skateboarding requires a legged robot to control a passive board through its feet alone. For quadrupeds, skateboarding has been achieved with trajectory optimization~\cite{xu2024optimization}, and basic maneuvers such as glide, push, and their transitions with RL using hand-designed rewards~\cite{ref11,ref12}. We go beyond these to tricks such as manuals. Since tricks require a prescribed sequence of poses and contacts that is hard to specify through rewards alone, we imitate the poses and contact patterns given by reference motions.

Success in skateboarding depends on which foot touches the ground or the board and when, and, for manuals, on the board state. In standard motion imitation, these interactions may not be reproduced for two reasons. First, contacts enter only as terms in a weighted sum of rewards, where brief contact transitions can be diluted by other terms, even with reward shaping, constraints, or discriminators~\cite{ref1,ref2,ref3,ref4,ref5,ref6,ref13,ref14,ref15}. Second, the reference advances regardless of contacts, either with time~\cite{ref7} or with pose tracking error~\cite{guided_rl}, so it can move on even when a pushing foot skims just above the ground without pushing off, while the pose remains nearly correct.

To address these issues, we present TrickDog, a framework consisting of reference acquisition from generated videos, an interaction gate, and GateNet with two-step training. Its core is the progress condition of the reference: we represent each condition as a gate, a value in $[0,1]$ that scales the progress rate. In addition to a pose gate based on pose tracking error, a contact gate stops progress when any foot's contact target does not match the reference, and, for manuals, a board gate stops it when the board is not tilted as much as the reference. We call the contact and board gates together the interaction gate. Contact thus becomes a condition for progress rather than only one reward term.

The interaction gate, however, cannot be computed directly on a real robot: foot contact sensors do not distinguish what a foot touches and degrade under repeated impacts~\cite{ref27}, and the board tilt requires external sensing, as in the motion-capture-based deployment of~\cite{guided_rl}. We therefore train GateNet, which takes a proprioceptive history and estimates the probability that each of the contact and board gates is open, using gates computed from privileged simulation information (privileged gate) as labels. Unlike prior work that estimates object states as policy inputs~\cite{ref14}, GateNet's output directly drives reference progress. We use it as a continuous gate (estimated gate) so that estimation errors do not abruptly stop progress, and fine-tune the policy with it (two-step training).

We obtain references from generated videos because skateboarding dogs, especially those performing tricks, are rare and hard to capture. Video generation models produce plausible motions from their learned priors, but these motions need not be physically accurate or feasible for a real dog: the reference only provides the form of the motion and the contact sequence, and the policy learns feasible details in simulation.

We test two hypotheses:
\begin{itemize}
\setlength{\itemsep}{0pt}\setlength{\parskip}{0pt}
\item \textbf{H1.} Using whether each foot's contact target and the board state match the reference as an additional progress condition reproduces the contact patterns and board states required for skateboarding more accurately than not using them.
\item \textbf{H2.} This progress condition can be estimated from proprioception alone, and a policy trained with the estimated condition can stably advance the reference on a real robot without additional sensors.
\end{itemize}

Our policies perform glide, push, tail manual, and nose manual on a real Unitree A1 without foot contact sensors or external sensing (Fig.~\ref{fig:teaser}), and preliminary results support both hypotheses.

\section{Related Work}

\textbf{Reference progress in motion imitation.}
Since DeepMimic~\cite{ref7}, RL-based motion imitation has been extended to quadrupedal skills from animal motions~\cite{ref9,ref10}, and AMP~\cite{ref15} matches motion distributions with a discriminator. Sleiman et al.~\cite{guided_rl} proposed the adaptive phase, which modulates progress by base and object tracking errors with a policy residual, achieving robust multi-contact loco-manipulation. As discussed in Sec.~\ref{sec:intro}, however, these methods may not ensure the timed contacts that tricks require, since contacts enter only as reward terms or the reference advances regardless of contacts.

\textbf{Robot skateboarding.}
Beyond the quadrupedal work discussed in Sec.~\ref{sec:intro}, humanoids have learned human pushing styles with a discriminator~\cite{ref13} or tracked human and board motion capture~\cite{ref14}. Such motion data, however, are hard to obtain for dog tricks; we instead use references from generated videos to learn tricks such as manuals.
Concurrently, Bhatt et al.~\cite{blindskate} demonstrated humanoid skateboard tricks from proprioception alone.

\begin{figure*}[t]
\centering
\includegraphics[width=.8\textwidth]{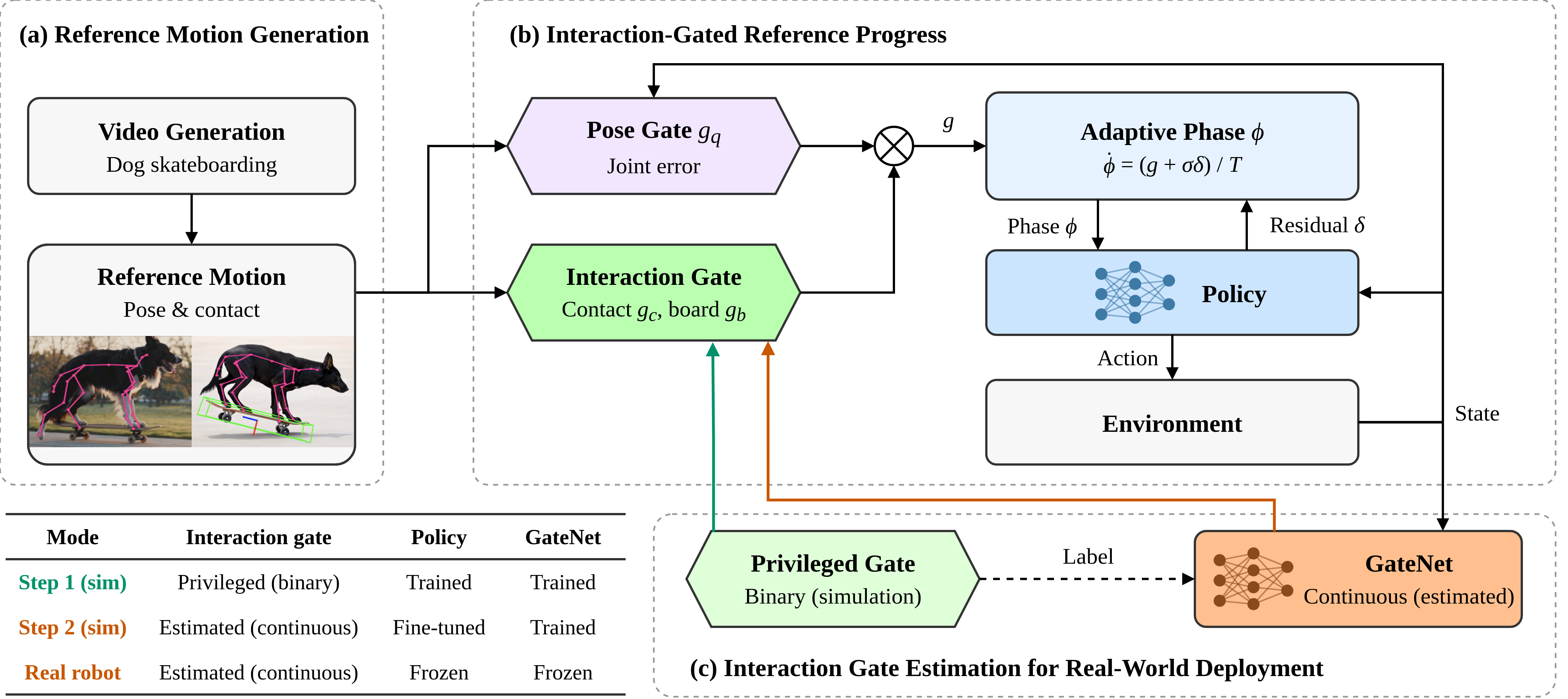}
\caption{
Overview. (a) References from generated videos, with estimated dog and board poses for glide and nose manual. (b) The reference advances by $g$, the product of the pose gate and our interaction gate, through the adaptive phase~\cite{guided_rl} with residual $\delta$. (c) The interaction gate is privileged in Step 1 and estimated by GateNet in Step 2 and on the real robot.
}
\label{fig:overview}
\end{figure*}

\textbf{Learning skills from videos.}
Motions reconstructed from real monocular videos have been used as references~\cite{ref16,ref17,ref18,ref19}. Video generation models can produce motions for which real footage is scarce, and generated videos have served as robot plans~\cite{ref20}, rewards~\cite{ref23}, and humanoid~\cite{ref24,ref25} and quadrupedal~\cite{unimo} references. We estimate both dog and board poses from generated videos to obtain references for quadrupedal board interaction.

\textbf{Proprioceptive contact and state estimation.}
Since foot contact sensors are costly and not always available~\cite{ref27,ref28}, contacts have been estimated without contact sensors by fusing kinematics and dynamics~\cite{ref26,ref31,ref32} or by learning from proprioception~\cite{ref28}. With privileged simulation labels, terrain properties~\cite{ref34,ref35}, base velocity and contact probabilities~\cite{ref36}, and object states~\cite{ref14} have been estimated from proprioception, and object poses have been shown to be decodable from short proprioceptive histories~\cite{ref37}. Our GateNet is close to Lin et al.~\cite{ref28} and Ji et al.~\cite{ref36}, but it estimates the probability that the conditions required by the reference are satisfied and uses it to advance the reference rather than as a policy observation.

\section{Method}
\label{sec:method}

Fig.~\ref{fig:overview} shows our framework. We obtain references from generated videos (Sec.~\ref{sec:ref_gen}), advance them with the pose gate multiplied by the interaction gate (Sec.~\ref{sec:int_gated_ref_prog}), and estimate the interaction gate with GateNet for real-world deployment (Sec.~\ref{sec:gate_esti_for_robot}). Implementation details are in Sec.~\ref{sec:impl}.

\subsection{Reference Motion Generation}
\label{sec:ref_gen}

We generate reference videos with Sora 2 (glide, push) and Grok Imagine (manuals), estimate the dog's in-place 3D pose with DigiDogs~\cite{ref38} (Fig.~\ref{fig:overview}a), and retarget it to A1 using the code of Peng et al.~\cite{ref9}. For manuals, we also estimate the board rotation with Depth Anything V2~\cite{ref40} and FoundationPose~\cite{ref39}. Each frame contains the base orientation, joint positions and velocities, foot positions, board orientation, and per-foot contact targets (none, ground, or board) labeled manually.

\subsection{Interaction-Gated Reference Progress}
\label{sec:int_gated_ref_prog}

\textbf{Adaptive-phase-based progress.} To make the reference advance only when the contact targets and the board state also match, we build on the adaptive phase of Sleiman et al.~\cite{guided_rl}. The phase $\phi$ increases at $\dot{\phi} = (g + \sigma\delta)/T$, where $g \in [0,1]$ is a gate, $\delta$ is a policy residual, $T$ is the reference length, and $\sigma$ is a small constant; the reference advances at roughly its original speed when $g=1$ and effectively stops when $g=0$. Rewards and gates use the reference frame at $\phi$, and a progress reward increases as $\phi$ approaches the nominal phase reached at the original speed. 

As in the adaptive phase, $g$ is a product of conditions; we compose it as $g = g_q g_c g_b$ of a pose gate, a contact gate, and a board gate, and call $g_c g_b$, which checks the interactions among the robot, the ground, and the board, the interaction gate. Because the gates are multiplied, the reference stops when the interaction gate is closed even if the pose is correct, so the policy must produce the required pose, contacts, and board state to obtain the progress reward.

\textit{Pose gate $g_q$.} Since our reference has no global base position, we adopt the form of~\cite{guided_rl} but use the mean squared joint position error $e_q$: $g_q = \min(k\,e^{-(\ln k/m)e_q}, 1)$, which is 1 within the tolerance $m$ and decays exponentially beyond it, with steepness $k>1$.

\textit{Contact gate $g_c$.} $g_c$ is 1 if the contact targets (none, ground, or board) of all four feet match the reference and 0 otherwise. In simulation, contact targets are determined from foot heights and contact forces; a board contact requires pressing the deck with at least 15~N along its normal so that the policy controls the board rather than resting on it. For manuals, the pressing feet must also be on the tail or nose slope before lifting.

\textit{Board gate $g_b$.} $g_b$ is 1 when the board pitch is at least the reference while the board is lifted and held, and at most the reference while it is lowered; it is 1 in all other segments and maneuvers. The board thus need not match the reference angle exactly but must be lifted or lowered at least as much.

\textbf{Rewards.} The reward consists of the progress reward, tracking terms (joint positions, base orientation, foot positions, and contact targets), and regularization. We add a board velocity reward for push, and for manuals, a board pitch tracking reward and a reward for lifting the board slightly to aid early exploration.

\subsection{Interaction Gate Estimation for Real-World Deployment}
\label{sec:gate_esti_for_robot}

\textbf{GateNet and estimated gate.} The pose gate can be computed from joint positions on a real robot, but the interaction gate requires privileged information available only in simulation; we therefore call it the \textit{privileged gate}. On the real robot, GateNet estimates it from a recent history of proprioceptive states (joint positions and velocities, base angular velocity, and projected gravity), previous actions, and the phase, outputting the probability that each of the contact and board gates is open, calibrated with Platt scaling~\cite{ref45}. Thresholding this probability into a binary gate would interrupt progress when the estimate fluctuates around the threshold and stall it when the probability drops overall on the real robot. We therefore convert it into a continuous \textit{estimated gate} that is 1 above a threshold of 0.6 and decreases below it, so that the reference slows down slightly rather than stopping.

\textbf{Two-step training.} GateNet and the policy are trained in two steps (Fig.~\ref{fig:overview}).

\textit{Step 1 (privileged-gate training):} The policy is trained with the reference advanced by the privileged gate, while GateNet is trained on buffered histories with a binary cross-entropy loss using the privileged gate as labels.

\textit{Step 2 (estimated-gate fine-tuning):} The policy is fine-tuned with the same reward while the reference is advanced by the estimated gate, so that it adapts to GateNet's estimates. GateNet continues learning with a smaller learning rate to correct errors in newly visited states.

\textit{Real robot:} The reference is advanced by the estimated gate, with no further training.

\subsection{Implementation Details}\label{sec:impl}

\textbf{Simulation and policy.} Policies are trained for a Unitree A1 in Isaac Lab~\cite{ref41}, with each skateboard truck modeled as passive tilt and steering joints. The policy observes proprioceptive states, a velocity command, and the phase, outputs 12 joint targets and $\delta$, and is trained with PPO~\cite{ref44} using an asymmetric critic~\cite{ref43} that also observes base velocity, contact targets, and board state. GateNet uses a self-attention history encoder with separate heads for the contact and board gates.

\textbf{Domain randomization.} During training, we randomize the board mass, robot center of mass, ground and board friction, truck stiffness, motor strength, and command latency, and add noise to observations.

\textbf{Skill transitions.} Transitions are learned with separate policies without the interaction gate, since they have no reference videos and thus no contact labels. As in HUSKY~\cite{ref13}, a transition policy tracks a trajectory interpolated in the board frame toward the first pose of the target skill and then hands control over. Unlike HUSKY, our skill policies are separate, so we also reward the target skill's reference progress and success after the handover.

Further details, including rewards, randomization ranges, the GateNet architecture, hyperparameters, the estimated gate function, transition policy training, and the real-robot setup, will be provided in a future version of this paper.

\section{Experiments}\label{sec:exp}

We first present real-robot results (Sec.~\ref{sec:exp_real}), then test H1 by comparing progress methods and gate configurations in simulation (Sec.~\ref{sec:exp_comp_abl}), and H2 by evaluating GateNet's estimation accuracy (Sec.~\ref{sec:exp_gatenet}) and the effect of two-step training and continuous gating on the real robot (Sec.~\ref{sec:exp_twostages}).

\subsection{Skateboarding Maneuvers on a Real Unitree A1}
\label{sec:exp_real}

Table~\ref{tab:real_skills} reports the results of running the learned policies on a real Unitree A1 with proprioception only (Fig.~\ref{fig:teaser}), with 10 trials per maneuver. A trial succeeds if the robot completes the reference without falling or stalling: four cycles for push and one cycle for the others, including lifting, balancing, and lowering the board for manuals; a transition succeeds if the subsequent maneuver completes one cycle. Nose manual failed when the tail was lifted too far so that the nose touched the ground, or when the robot lost balance right after lowering the board, and push-to-glide failed once when the robot lost balance while stepping onto the board. Videos are available on the project page.

\begin{table}[t]
\centering
\caption{Results of skateboarding maneuvers on a real Unitree A1.}
\label{tab:real_skills}
\begin{tabularx}{\columnwidth}{@{}l X c@{}}
\toprule
Maneuver & Description & Success \\
\midrule
\multicolumn{3}{@{}l}{\textit{Basic maneuvers}} \\
Glide & Keep all four feet on the board & 10/10 \\
Push & Push off the ground with the hind feet & 10/10 \\
\midrule
\multicolumn{3}{@{}l}{\textit{Tricks}} \\
Tail manual & Balance on the back wheels with the nose lifted & 10/10 \\
Nose manual & Balance on the front wheels with the tail lifted & 8/10 \\
\midrule
\multicolumn{3}{@{}l}{\textit{Transitions}} \\
Glide $\rightarrow$ Push & Move the hind feet from board to ground & 10/10 \\
Push $\rightarrow$ Glide & Move the hind feet from ground to board & 9/10 \\
\bottomrule
\end{tabularx}
\end{table}

\subsection{Comparison and Ablation (H1)}
\label{sec:exp_comp_abl}

\begin{table*}[!t]
\centering
\caption{Comparison and ablation in simulation. All policies are Step-1 policies trained with privileged gate.}
\label{tab:comp_abl}
\footnotesize
\setlength{\tabcolsep}{2.0pt}
\begin{tabular}{lccccc@{}p{6pt}@{}cccc}
\hline
\multirow{3}{*}{Method} & \multicolumn{5}{c}{Push} & & \multicolumn{4}{c}{Tail manual} \\
\cline{2-6}\cline{8-11}
 & \multicolumn{2}{c}{Contact Acc. $\uparrow$} & Ground & Board Vel. & \multirow{2}{*}{Joint Err. $\downarrow$} & & \multicolumn{2}{c}{Contact Acc. $\uparrow$} & Pitch & \multirow{2}{*}{Joint Err. $\downarrow$} \\
\cline{2-3}\cline{8-9}
 & time & phase & Recall $\uparrow$ & (m/s) $\uparrow$ & & & time & phase & Acc. $\uparrow$ & \\
\hline
DeepMimic~\cite{ref7} & 80.2\% & 80.6\% & 21.5\% & 0.089 & 10.1$^\circ$ & & 98.5\% & 98.5\% & 28.6\% & 9.7$^\circ$ \\
Guided RL~\cite{guided_rl} & 0.1\% & 0.1\% & 80.2\% & 0.024 & 20.4$^\circ$ & & 0.4\% & 0.4\% & 52.5\% & 27.9$^\circ$ \\
Ours (w/o pose gate) & 80.9\% & 98.7\% & 97.1\% & 0.320 & 17.4$^\circ$ & & 96.6\% & 99.7\% & 99.6\% & 21.7$^\circ$ \\
Ours (w/o contact gate) & 5.6\% & 5.7\% & 69.1\% & 0.194 & 6.7$^\circ$ & & 26.5\% & 29.0\% & 99.4\% & 7.7$^\circ$ \\
Ours (w/o board gate) & -- & -- & -- & -- & -- & & 94.4\% & 98.6\% & 28.3\% & 6.7$^\circ$ \\
\rowcolor{oursbg}Ours & 83.7\% & 98.8\% & 98.7\% & 0.343 & 7.5$^\circ$ & & 91.1\% & 99.1\% & 98.3\% & 9.6$^\circ$ \\
\hline
\end{tabular}
\end{table*}

To test H1, we compare how accurately contact patterns and board states are reproduced under different progress methods and gate configurations on push and tail manual (Table~\ref{tab:comp_abl}). Since this comparison requires the true contact targets and board pitch at every step, we evaluate in simulation over 2048 episodes. Moreover, since H1 concerns the effect of the progress condition itself, all methods are compared as Step-1 policies advanced with privileged gate, excluding GateNet's estimation errors.

\textbf{Baselines.} DeepMimic~\cite{ref7} advances the reference with time and uses our reward without the progress term, with tripled tracking weights including contact targets. Guided RL~\cite{guided_rl} modulates progress by base and object tracking errors but not joint errors; since our reference lacks the global base position, we use the base orientation error, plus the board pitch error for tail manual. Ours (w/o $\cdot$) removes each gate; w/o contact gate is close to~\cite{guided_rl} with joint position errors.

\textbf{Metrics.} Contact accuracy (Contact Acc.) is the fraction in which the contact targets of all four feet match the reference, computed over time or, as we define, over reference progress (phase). A mismatch while the reference pauses lowers only the time-weighted value, so the phase-weighted value measures whether the reference advances with correct contacts. Ground contact recall (Ground Recall) is the phase-weighted fraction of reference ground contacts actually made, and board pitch accuracy (Pitch Acc.) is the phase-weighted fraction in which the board gate is open. These and phase-weighted contact accuracy are the primary metrics for H1.
Joint Err. is the RMS joint position error.

\textbf{Results.} DeepMimic missed most brief ground contacts in push (21.5\% recall), barely propelling the board, and failed to lift the nose in tail manual; its high contact accuracy there reflects that all four feet stay on the board for most of the motion, while the difference appears in pitch accuracy. Guided RL advanced even when the legs did not follow the reference. W/o contact gate had the lowest joint error in push but a phase-weighted contact accuracy of only 5.7\%, and in tail manual it lifted the nose while stepping on the ground with one hind foot, showing that contacts can be wrong even when the pose is close. Without the board gate, the policy failed to lift the nose despite the lifting reward (28.3\% pitch accuracy), and without the pose gate, it matched contacts but deviated in pose. Only our method reproduced the contact patterns and board states while maintaining the pose, supporting H1.

\subsection{GateNet Estimation Accuracy (H2)}
\label{sec:exp_gatenet}

\begin{table}[!t]
\centering
\caption{GateNet estimation performance in simulation.}
\label{tab:gatenet}
\footnotesize
\setlength{\tabcolsep}{1.8pt}
\begin{tabular}{llcccc}
\hline
\multirow{2}{*}{Maneuver} & \multirow{2}{*}{Gate} & \multirow{2}{*}{Accuracy $\uparrow$} & Open-gate & Closed-gate & \multirow{2}{*}{AUC $\uparrow$} \\
 & & & Recall $\uparrow$ & Recall $\uparrow$ & \\
\hline
Glide & Contact & 97.9\% & 99.6\% & 54.7\% & 0.971 \\
Push & Contact & 88.8\% & 95.9\% & 52.7\% & 0.918 \\
\multirow{2}{*}{Tail manual} & Contact & 97.3\% & 98.9\% & 55.5\% & 0.943 \\
 & Board  & 96.3\% & 98.3\% & 71.2\% & 0.983 \\
\hline
\end{tabular}
\end{table}

To test whether the interaction gate can be estimated from proprioception alone, we advance Step-2 policies with GateNet in simulation and compare its estimated probabilities with the privileged gate at every step (Table~\ref{tab:gatenet}). A gate is judged open when the probability is at least 0.6, and the open-gate (closed-gate) recall is the fraction of steps with an open (closed) privileged gate judged the same way. Since gates are open most of the time, we also report the AUC, which measures how consistently the probability is lower for closed gates than for open ones (1: perfect, 0.5: chance).

GateNet achieved an AUC above 0.9 for all evaluated maneuvers. Open-gate recall exceeded 95\%, but closed-gate recall of the contact gate was around 50\%, mostly because brief mismatches of 0.1~s or less were missed or detected one or two steps late. Such brief misses did not prevent stable progress on the real robot (Sec.~\ref{sec:exp_twostages}).

\subsection{Effect of Two-Step Training and Continuous Gating (H2)}
\label{sec:exp_twostages}

\begin{table}[!t]
\centering
\caption{Effect of fine-tuning and estimated gate type on push.}\label{tab:6_4}
\footnotesize
\setlength{\tabcolsep}{2.2pt}
\begin{tabular}{clcccc}
\hline
\multirow{3}{*}{\shortstack{Fine-\\tuning}} & \multirow{3}{*}{Estimated gate} & \multicolumn{2}{c}{Simulation} & \multicolumn{2}{c}{Real robot} \\
\cline{3-6}
 & & \multirow{2}{*}{Success $\uparrow$} & Relative & \multirow{2}{*}{Success $\uparrow$} & Relative \\
 & & & phase speed & & phase speed \\
\hline
$\times$ & Binary & 1.8\% & 0.70 & 0\% & 0.06 \\
$\times$ & Continuous & 79.2\% & 0.83 & 30\% & 0.44 \\
$\checkmark$ & Binary & 38.6\% & 0.71 & 0\% & 0.71 \\
\rowcolor{oursbg}$\checkmark$ & Continuous (Ours) & 84.8\% & 0.98 & 100\% & 0.99 \\
\hline
\end{tabular}
\end{table}

To test whether a policy trained with the estimated gate can stably advance the reference on a real robot, we compare push with and without fine-tuning and with binary (thresholded at 0.6) or continuous estimated gates (Table~\ref{tab:6_4}), over 10 real-robot trials and 2048 simulated episodes with the criterion of Sec.~\ref{sec:exp_real}; the relative phase speed is the average phase speed relative to the reference speed.

With binary gates, all real-robot trials failed: without fine-tuning, the probability stayed below the threshold and the gate rarely opened; with fine-tuning, the policy completed the first cycle but did not return close enough to the starting pose of the next cycle, so the reference stalled. With the continuous gate, the reference advanced even at low probabilities, but the policy without fine-tuning often stalled as the gate closed again during repeated cycles. Notably, this policy performed similarly to ours in simulation (79.2\% vs. 84.8\%) but not on the real robot (30\% vs. 100\%), likely because GateNet's estimates on the real robot differ from those in simulation and only the fine-tuned policy is adapted to this change. Our method repeated push without stalling in all trials with a relative phase speed of 0.99, supporting H2.

\section{Future Work}

The preliminary results support both hypotheses for the evaluated maneuvers. We will extend our system to maneuvers that change the board direction, such as kickturns, and to continuous riding that chains basic maneuvers and tricks on the real robot. We will also attempt the ollie, which requires a precise contact sequence and was noted as a limitation in prior quadrupedal skateboarding~\cite{ref11}, and examine whether the gates can be estimated when board contact is momentarily lost. Finally, we will compare with further alternatives for handling contacts and estimating gates, and evaluate gate estimation on the real robot against measured ground truth.

\section{Conclusion}
We presented a framework for quadrupedal skateboarding tricks that uses contact targets and board states as progress conditions through an interaction gate and estimates the gate from proprioception with GateNet, enabling a real robot to perform glide, push, tail manual, and nose manual without additional sensors. Our preliminary findings are as follows.
\begin{itemize}
\setlength{\itemsep}{0pt}\setlength{\parskip}{0pt}
\item Critical interactions such as contacts and board states may not be sufficiently induced by rewards alone: time-based progress missed most brief ground contacts despite tripled tracking weights (H1).
\item When interactions occur in a fixed order, the reference should advance only after the preceding one is achieved: without the board gate, the reference advanced to landing before the nose was lifted, and the policy failed to lift it despite the lifting reward (H1).
\item An estimator's output can drive reference progress rather than serve as a policy input, but the gate must be continuous and the policy fine-tuned to it for stable progress on the real robot (H2).
\end{itemize}
A limitation is that contact targets must be labeled manually. Moreover, since the board is not observed directly, the robot's position relative to it may drift and hinder skill transitions.
\clearpage
\bibliographystyle{plainnat}
\bibliography{references}

\end{document}